%% file: main.tex
\documentclass[iicol,letterpaper,10pt,sn-mathphys-num,label=,nodate]{lucid}

\makeatletter
\patchcmd{\lcd@printauthors}
  {\ifnum\lcd@c=\@ne\ifnum\lcd@aucount>\@ne *\fi\fi\ifnum\lcd@e=\@ne \textdagger\fi}
  {\ifnum\lcd@e=\@ne *\fi\ifnum\lcd@c=\@ne\ifnum\lcd@aucount>\@ne \textdagger\fi\fi}
  {}{\PackageWarning{main}{author-mark patch failed}}
\renewcommand\lcd@printnotes{%
  \def\lcd@ic{\lcd@mailicon}%
  \iflcd@equal
    \lcd@note{*}{}{\lcd@equaltext}%
  \fi
  \ifx\lcd@corremails\@empty\else
    \lcd@note{\ifnum\lcd@aucount>\@ne \textdagger\fi}{\lcd@ic}{%
      Contact: %
      \lcd@corremails}%
    \def\lcd@ic{}%
  \fi
  \def\lcd@tmp{all}%
  \ifx\lcd@o@emails\lcd@tmp
    \ifx\lcd@otheremails\@empty\else
      \lcd@note{}{\lcd@ic}{%
        \ifx\lcd@corremails\@empty \lcd@maillabel \else Other authors: \fi
        \lcd@otheremails}%
    \fi
  \fi
  \ifx\lcd@presentaddress\@empty\else
    \lcd@note{}{}{Present address: \lcd@presentaddress}%
  \fi
  \ifx\lcd@artnote\@empty\else\lcd@note{}{}{\lcd@artnote}\fi
  \ifx\lcd@miscnote\@empty\else\lcd@note{}{}{\lcd@miscnote}\fi}
\makeatother
\makeatletter
\patchcmd{\lcd@maketitle}{\iflcd@iicol \hsize\dimexpr 150mm\relax \linewidth\hsize \fi}{}{}{\PackageWarning{main}{title-width patch failed}}
\makeatother
\usepackage{amsmath}
\usepackage{multirow}
\usepackage{array}
\usepackage{enumitem}
\usepackage{bm}
\usepackage{listings}
\usepackage[most]{tcolorbox}  
\usepackage{placeins}   
\graphicspath{{figures/}}

\makeatletter
\providecommand{\doiurl}{\begingroup\catcode`\_=12 \catcode`\%=12 \catcode`\#=12 \agr@doi}
\newcommand{\agr@doi}[1]{\endgroup\href{https://doi.org/#1}{\nolinkurl{https://doi.org/#1}}}
\makeatother

\setlist{nosep,leftmargin=1.2em}

\makeatletter
\renewcommand{\paragraph}[1]{\par\addvspace{3pt}\noindent{\bfseries #1}\hspace{0.5em}\ignorespaces}
\makeatother

\newcommand{\ours}{\textsc{Registrar}}   
\newcommand{\oursfull}{\textbf{REGIS}tration \textbf{T}hrough \textbf{R}easoning, \textbf{A}cting, and \textbf{R}evising}   
\newcommand{\gpt}{GPT-6.1 Sol}
\newcommand{\opus}{Claude Opus 5.5}
\newcommand{\gemini}{Gemini 4 Argon}
\newcommand{\qwen}{Qwen 3.8 Max}

\newcommand{\px}{\,px}
\newcommand{\ci}[2]{[#1,\,#2]}
\newcommand{\panel}[1]{\textbf{#1}}
\newcommand{\figref}[1]{Fig.~\ref{#1}}
\newcommand{\tabref}[1]{Table~\ref{#1}}
\newcommand{\secref}[1]{Sec.~\ref{#1}}
\newcommand{\etal}{et~al.}
\newcommand{\epigraph}[2]{\par\vspace{2pt}\noindent\hfill\begin{minipage}{0.9\columnwidth}\raggedleft
  {\small\itshape #1\par}\vspace{3pt}{\footnotesize ---\,#2\par}\end{minipage}\par\vspace{9pt}}

\supplement{sections/09_supplement}

\begin{document}

\title[\textsc{Registrar}: Multimodal remote sensing image registration in the agentic era]{\textsc{Registrar}: Multimodal Remote Sensing Image Registration in the Agentic Era}

\author[1,2]{\fnm{Pengyu} \sur{Dai}}\equalcont{These authors contributed equally to this work.}
\author*[1,2]{\fnm{Hongruixuan} \sur{Chen}}\email{qschrx@gmail.com}\equalcont{These authors contributed equally to this work.}
\author[1,2]{\fnm{Jian} \sur{Song}}
\author[1]{\fnm{Clifford} \sur{Broni-Bediako}}
\author[1]{\fnm{Hao} \sur{Zheng}}
\author[2,1]{\fnm{Weihao} \sur{Xuan}}
\author[2]{\fnm{Yuzeng} \sur{Chen}}
\author[1]{\fnm{Junshi} \sur{Xia}}
\author*[2,1]{\fnm{Naoto} \sur{Yokoya}}\email{yokoya@k.u-tokyo.ac.jp}

\affil[1]{\orgdiv{RIKEN Center for Advanced Intelligence Project (AIP)}, \orgname{RIKEN}, \orgaddress{\city{Chūō-ku}, \postcode{103-0027}, \state{Tokyo}, \country{Japan}}}
\affil[2]{\orgdiv{Graduate School of Frontier Sciences}, \orgname{The University of Tokyo}, \orgaddress{\city{Kashiwa}, \postcode{277-8561}, \state{Chiba}, \country{Japan}}}
\authorrunning{Dai, Chen et al.}

\logo[height=10.4mm]{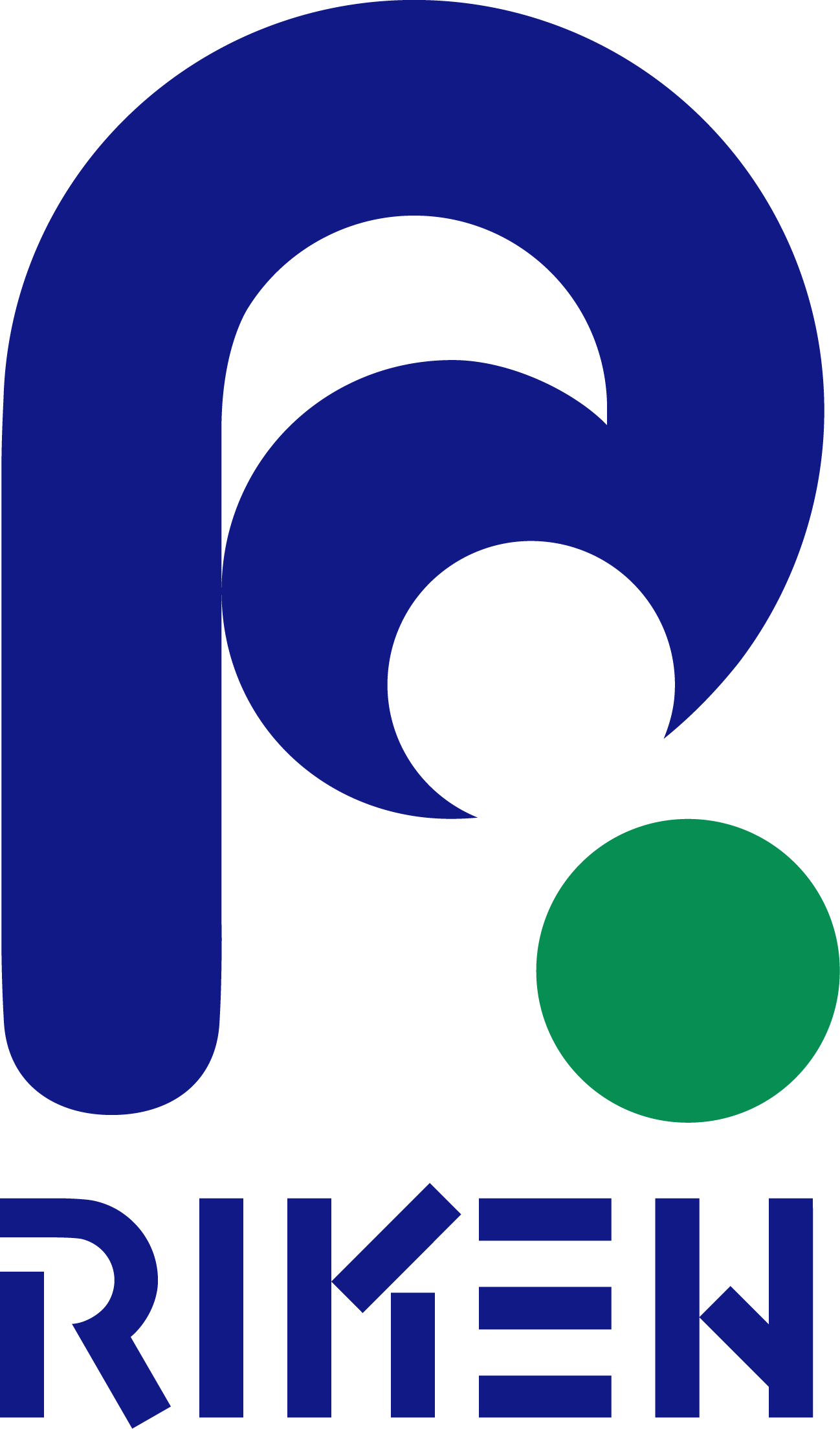}
\logo[height=7.6mm]{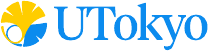}

\input{sections/00_abstract}

\maketitle

\input{sections/01_introduction}
\input{sections/02_related}
\input{sections/03_method}
\input{sections/04_experiments}
\input{sections/05_ablations}
\input{sections/06_downstream}
\input{sections/07_analysis}
\input{sections/08_discussion}

\bibliography{refs}

\end{document}

%% file: sections/00_abstract.tex
\begin{abstract}
Sub-meter optical and synthetic aperture radar (SAR) registration remains difficult because the sensors differ in physics and geometry, and terrain relief causes spatially varying misalignment.
Conventional pipelines fix tile size, matcher, and geometric model in advance and return results even when a scene defies those choices, leaving human analysts to catch failures by inspecting enlarged views and revising the procedure.
To automate this adaptive judgment, we present \ours{} (\oursfull{}), a training-free framework that delegates registration to large language model (LLM) agents capable of writing code, invoking tools, and inspecting images.
Equipped with interchangeable matchers, a dense displacement field tool, and a full-resolution visual memory, an agent registers each scene without a prescribed workflow.
Across 15 full sub-meter scenes from BRIGHT and SpaceNet-9 (0.31–0.96 m, up to 33,000 pixels on the longer side), agents from four vendors improve every scene over delivered georeferencing, reducing the mean error at hidden tie points from 49.4 to 10.6–15.8 pixels at US\$2–5 and 50–98 minutes per scene. 
The top two achieve a lower mean error than tie-point interpolation.
Whereas fixed pipelines built from the same tools each degrade at least one scene, the agents adapt matching to the scene and visually verify candidates, even rejecting a field with low held-out match error upon spotting terrain distortion.
Rather than replacing matchers, this framework puts them to better use and readily integrates stronger matchers and LLMs as they emerge.
Serving as the baseline for the 2027 IEEE GRSS Data Fusion Contest, our framework marks the shift of multimodal registration into an agentic era.
\end{abstract}

%% file: sections/01_introduction.tex
\section{Introduction}
\label{sec:intro}

\begin{figure*}[tp]
\centering
\includegraphics[width=\textwidth]{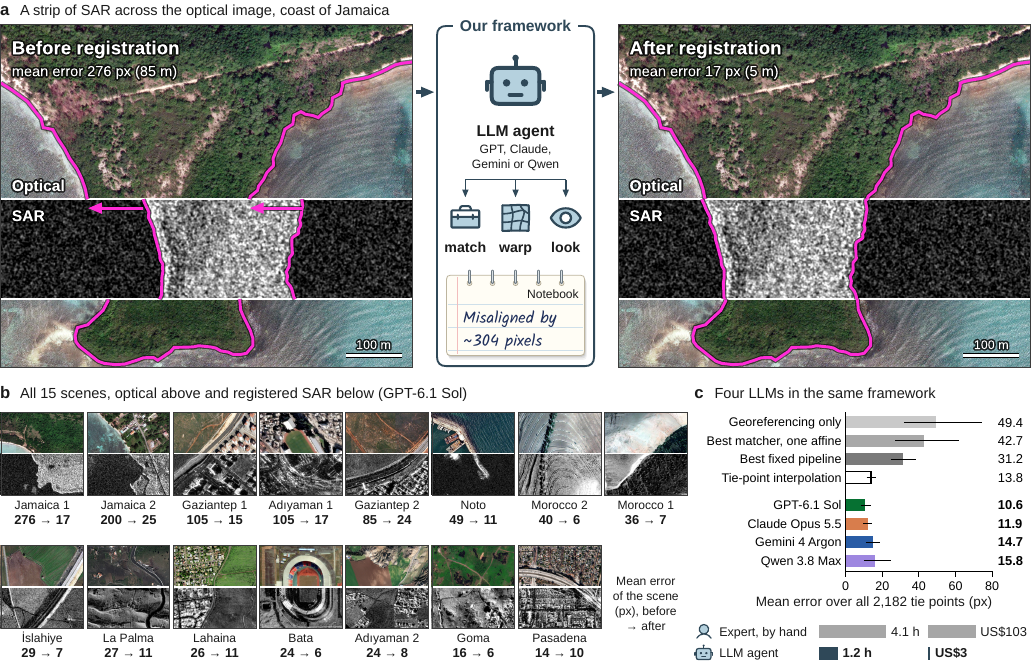}
\caption{\textbf{A general framework in which an LLM agent registers SAR to optical images.}
\panel{a},~A strip of SAR across the optical image of one coast (Hurricane Melissa, Jamaica, 2025): as delivered, the SAR shore lies far off the optical one; after registration by \gemini{}, the two join.
\panel{b},~One window of each of the 15 scenes, registered by \gpt{}.
\panel{c},~Mean error over all tie points, with 95\% confidence intervals: all four LLMs lie well below the best of six matchers and the best of ten fixed pipelines built from the same tools. Below, the median time and cost per scene of the LLM agents, which run unattended (60 runs), and of four experts who registered four other scenes by hand (\figref{fig:effort}).}
\label{fig:teaser}
\end{figure*}

\epigraph{\ldots discipline is certainly not enough in itself to produce intelligence. That which is required in addition we call initiative.}{Alan M. Turing, \emph{Intelligent Machinery} (1948)~\cite{turing1948intelligent}}

\noindent Since the first aerial photographs of the mid-nineteenth century~\cite{rees2013physical}, remote sensing has followed two enduring trends: Earth observation sensors have grown in number and diversity, and processing their data has become increasingly automated.
The Landsat program has monitored the land surface continuously since 1972~\cite{wulder2022fifty}, and commercial constellations now acquire optical and synthetic aperture radar (SAR) imagery of almost any site at sub-meter resolution within days of an event.
These two modalities are strongly complementary: optical sensors capture reflected sunlight in readily interpretable images, whereas SAR actively illuminates the surface, penetrates clouds and darkness, and responds to surface structure and moisture~\cite{moreira2013tutorial}.
Combined, they benefit applications ranging from land-cover mapping~\cite{schmitt2016data} to rapid damage mapping after disasters~\cite{adriano2021learning}.

Combining the two modalities first requires registration, that is, mapping each pixel of one image to the corresponding ground point in the other~\cite{zitova2003image}.
For optical and SAR imagery, registration remains notoriously difficult~\cite{jiang2021review,zhang2025multi,han2026multi}.
The two modalities share little visual appearance: SAR is dominated by speckle and bright returns from sensor-facing surfaces, and because it locates echoes by range rather than angle, it introduces terrain layover and foreshortening.
Moreover, the georeferencing delivered with satellite products can be offset by tens of meters, and terrain relief causes this offset to vary spatially across a scene.
At sub-meter resolution, such misalignment reaches tens or even hundreds of pixels (\figref{fig:teaser}\panel{a}).

\begin{figure*}[tp]
\centering
\includegraphics[width=\textwidth]{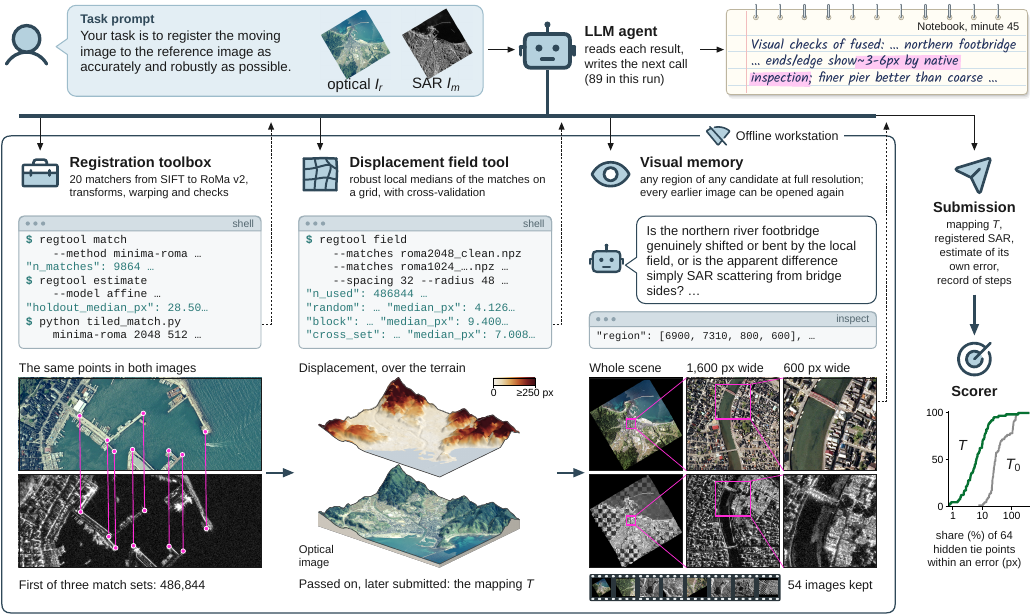}
\caption{\textbf{\ours{}, with real calls of one run} (\gpt{}, 2024 Noto Peninsula earthquake, Japan).
The LLM agent drives three groups of tools in an offline workstation, keeps a notebook and submits a mapping $T$, which is scored afterwards at hidden tie points ($T_0$, georeferencing); each call shown builds on the result of the one before.
Texts are verbatim but abridged.}
\label{fig:harness}
\end{figure*}

Decades of research have yielded modality-robust descriptors~\cite{ye2017robust,li2020rift} and, more recently, cross-modal learned matchers~\cite{ren2025minima}.
In practice, these components are assembled into fixed pipelines that tile the scene, match features, filter outliers, and fit a geometric transform.
Each step locks in a decision before the scene is ever observed: the ground extent of a tile, which matcher and correspondences to trust, whether a global or local model is required, and when a result is acceptable.
Because the right choice varies from scene to scene, a fixed pipeline supplies discipline without initiative: it executes its preset sequence and returns a result even when the scene defies those choices.
Compounding this gap, many methods are developed and evaluated on small, pre-aligned patches~\cite{schmitt2018sen12,xiang2020automatic}, where full-scene failures never arise.
When accuracy matters, difficult scenes still fall to human analysts, who inspect the imagery, hypothesize the source of error, test alternatives, and revise the workflow when a candidate fails.
Much of this expertise is perceptual: judging in enlarged views of visually dissimilar images whether roads and ridges align within a few pixels, and spotting where a candidate mapping distorts the terrain.

Automating this adaptive judgment requires a system that can both operate registration tools and visually inspect their outputs.
Large language model (LLM) agents now write and execute code and orchestrate tools over long horizons~\cite{yao2023react,yang2024sweagent,wang2025openhands}, and in remote sensing they already answer geospatial queries, run analyses, and draft reports~\cite{singh2024geollmengine,shabbir2025thinkgeo,feng2026earthagent}.
Whether they can perform the low-level visual perception that registration demands, however, remains an open question.
Multimodal LLMs have struggled with fine-grained visual correspondence and simple geometric judgments that humans find trivial~\cite{fu2024blink,tong2024eyes,rahmanzadehgervi2024vision}.
Recent visual harnesses such as VISTA~\cite{han2026vista} address this bottleneck by enabling models to inspect images at full resolution and reason across accumulated visual evidence.
This raises a central question: given the tools and full-resolution visual access of a human analyst, can an LLM agent take over multimodal registration, and what does it do differently from a fixed pipeline?

In this paper, we present \ours{} (\oursfull{}), a general framework for image registration with LLM agents (\figref{fig:teaser}\panel{a} and \figref{fig:harness}).
The framework fixes only the two ends of the task: what the agent receives, a pair of georeferenced images, and what it must deliver, a scorable geometric mapping between them.
In between, the agent operates as an analyst does, equipped with a toolbox of image matchers, a tool that converts correspondences into a dense displacement field, and a VISTA-based visual memory for inspecting any candidate region at full resolution and maintaining notes.
The framework requires no training, encodes no scene-specific rules, and prescribes no workflow.
All components are interchangeable: any LLM capable of tool use and image inspection can serve as the agent, and any new matcher can join the toolbox via a lightweight adapter.
Rather than replacing existing matchers, the framework provides a way to put them to better use.

We evaluate the framework on 15 full sub-meter optical--SAR disaster scenes from BRIGHT~\cite{chen2025bright,chen2026advancing} and SpaceNet-9~\cite{hansch2026spacenet}, where post-event SAR must be aligned with pre-event optical imagery across diverse terrain and temporal shifts, scored against hidden manual tie points.
Across four frontier LLM vendors, agents improve every scene over its delivered georeferencing, and the two strongest surpass leave-one-out interpolation between the tie points themselves (\figref{fig:teaser}\panel{c}).
In contrast, fixed pipelines built from the same tools match the agents on well-behaved scenes but degrade at least one scene each.
Ablations, run reconstructions, and agent notebooks reveal that this advantage stems less from matching itself than from scene-adaptive decisions and visual verification, demonstrating that multimodal LLMs can perform actionable low-level geometric judgment when given the right harness.

Our contributions are as follows.
\begin{itemize}
\item \textbf{Agentic registration framework.} We formulate multimodal remote sensing registration as a training-free, model- and matcher-agnostic agentic task combining interchangeable matchers, a dense displacement field tool, and full-resolution visual memory without a prescribed workflow (\secref{sec:method}).

\item \textbf{Evidence of actionable low-level visual perception.} Through ablations, step-by-step run reconstructions, and notebook analyses, we show that frontier LLM agents can judge cross-modal alignment at the pixel level and override flawed quantitative fits, tracing their advantage over identical-tool pipelines to scene-adaptive judgment (\secref{sec:ablations} and \secref{sec:analysis}).

\item \textbf{Full-scene validation and community baseline.} We establish a controlled full-scene optical--SAR evaluation against hidden tie points, identical-tool fixed pipelines, and downstream SAR building damage mapping, and release \ours{} as the baseline for the 2027 IEEE GRSS Data Fusion Contest (\secref{sec:experiments}).
\end{itemize}

%% file: sections/02_related.tex
\section{Related work}
\label{sec:related}

Optical--SAR registration has gone through two eras, one of handcrafted methods and one of learned methods~\cite{jiang2021review,zhang2025multi,han2026multi}.
We review both and then turn to LLM agents, which this work brings to the task.

\paragraph{Handcrafted registration.}
Because optical and SAR images share little intensity appearance, classical methods align structural cues instead.
Area-based approaches maximize modality-tolerant similarity metrics such as mutual information~\cite{viola1997alignment,suri2010mutual}, match dense structural descriptors as in HOPC and CFOG~\cite{ye2017robust,ye2019fast}, or apply frequency-domain phase correlation as packaged in the widely used co-registration tool AROSICS~\cite{scheffler2017arosics}.
Feature-based approaches adapt keypoint detectors to SAR~\cite{dellinger2015sarsift,xiang2018ossift} or construct phase-congruency features as in RIFT and RIFT2~\cite{li2020rift,li2023rift2}.
Each method provides a carefully engineered component, yet is typically executed with parameters fixed in advance.

\paragraph{Learned registration.}
Deep networks have been trained to score optical--SAR patch similarity~\cite{hughes2018identifying,hughes2020deep}, learn cross-modal keypoint features~\cite{cui2022mapnet}, translate between modalities~\cite{merkle2018exploring}, or directly regress geometric transforms~\cite{ye2022multiscale} and dense flow~\cite{sun2025gdros}; FHReg~\cite{yan2026ultra} specifically targets sub-meter imagery.
In parallel, general-purpose image matching has advanced from sparse detectors and matchers~\cite{lowe2004distinctive,detone2018superpoint,sarlin2020superglue,lindenberger2023lightglue,tyszkiewicz2020disk,zhao2023aliked,potje2024xfeat} to semi-dense and dense matchers~\cite{sun2021loftr,edstedt2023dkm,edstedt2024roma,edstedt2026roma}, some of which XoFTR~\cite{tuzcuoglu2024xoftr} and MINIMA~\cite{ren2025minima} adapt to cross-modal pairs.
Together with classical descriptors, robust estimators~\cite{fischler1981random,barath2019magsac,barath2020magsac}, and thin-plate splines~\cite{bookstein1989principal}, these matchers form the core toolbox that our agents invoke.

\paragraph{From patches to full scenes.}
Many learned methods are trained and evaluated on small, pre-aligned patches~\cite{schmitt2018sen12,xiang2020automatic,yan2026ultra}, and a recent review finds that most fail at sub-meter resolution~\cite{zhang2025multi}.
Full-scene benchmarks remain scarce: SpaceNet-9~\cite{hansch2026spacenet} poses optical--SAR alignment for disaster response, and Corley~\etal~\cite{corley2026are} show that for a single pretrained matcher, the surrounding protocol (geometric model, tile size, and inlier gating) alters registration error by up to 33$\times$.
We take this observation as our starting point: rather than introducing another matcher, we let an agent select among existing matchers and tailor the protocol to each scene.

\paragraph{LLM agents and harnesses.}
Language models that interleave reasoning and actions~\cite{yao2023react} or learn to call tools~\cite{schick2023toolformer} compose vision tools through programs or tool calls~\cite{gupta2023visual,suris2023vipergpt,shen2023hugginggpt,wu2023visual,hu2024visual}, execute code in sandboxes~\cite{wang2024executable,yang2024sweagent,wang2025openhands}, operate graphical interfaces~\cite{xie2024osworld}, and run scientific tools~\cite{boiko2023autonomous,bran2024augmenting}, often evaluated via hidden tests on long-horizon tasks~\cite{jimenez2024swebench,chan2025mlebench}.
Two lessons from this literature guide our design: the interface between model and tools strongly affects performance~\cite{yang2024sweagent,lu2026muse}, and a simple fixed pipeline can rival agents, making it an essential baseline~\cite{xia2025demystifying}.
Although multimodal LLMs remain weak at low-level visual correspondence and geometric reasoning~\cite{fu2024blink,tong2024eyes,rahmanzadehgervi2024vision}, visual tools and harnesses offer a path forward~\cite{hu2024visual,han2026vista}. In particular, VISTA~\cite{han2026vista} provides lossless visual memory and model-directed inspection, achieving perfect or near-perfect scores on the 25 public ARC-AGI-3 games, and serves as the foundation for our visual memory.
While medical registration has been cast as sequential decision making by a learned agent~\cite{liao2017artificial} and LLM agents have invoked registration as a preprocessing step~\cite{erdur2026agentic}, our framework is, to our knowledge, the first in which an LLM agent directly produces a geometric mapping scored by registration error, testing low-level visual perception end to end.

\paragraph{Agents in remote sensing.}
Remote sensing agents and benchmarks~\cite{singh2024geollmengine,guo2024remote,liu2024changeagent,chen2024llm,xu2026rsagent,feng2026earthagent,shabbir2025thinkgeo,shabbir2026openearthagent,ma2026eogym,xiao2026geommbench,zhao2026openearthagent,dai2026experience,xu2026remoteevolver} focus on question answering, geospatial analysis, and report generation, and are typically evaluated on answer or tool-call accuracy.
Several support SAR imagery~\cite{shabbir2025thinkgeo,ma2026eogym,wang2026can,wang2025disasterm3}, and recent studies identify silent tool errors, reprojection issues, and cross-sensor inconsistency as key open risks~\cite{liu2026rsureagent,munir2026agentic}.
None of these systems treats cross-sensor registration itself as the core task. Our framework directly addresses this geometric consistency gap by requiring agents to deliver a pixel-accurate mapping and resampled raster verified against hidden tie points.

%% file: sections/03_method.tex
\section{A framework for agentic registration}
\label{sec:method}

\ours{} enables an LLM agent to register a pair of remote sensing images as an expert analyst would.
It separates the design into two layers: the \emph{agentic task specification}, which defines the geometric objective, evaluation contract, deliverables, and iterative decision paradigm (\secref{sec:problem}); and the \emph{visual harness}, the offline workstation and tool interface that governs what the agent can compute and inspect (\secref{sec:harness}).

\subsection{Problem formulation and agentic paradigm}
\label{sec:problem}

\paragraph{Geometric objective.}
Let $I_r$ denote the \emph{reference} image on pixel grid $\Omega_r$ and $I_m$ the \emph{moving} image of the same area on $\Omega_m$; in this study, $I_r$ is a sub-meter optical image and $I_m$ is a SAR image.
Each product carries provider georeferencing, $G_r$ and $G_m$, mapping image pixels to geographic coordinates.
Composing them yields the initial mapping implied by georeferencing alone,
\begin{equation}
  T_0 = G_m^{-1}\circ G_r:\ \Omega_r\rightarrow\Omega_m ,
\end{equation}
which places every reference pixel in the moving image without looking at either image.
Registration seeks a mapping $T:\Omega_r\rightarrow\Omega_m$ that places every reference pixel at its true corresponding location in $I_m$.Because SAR range geometry varies with terrain elevation, $T$ generally departs from $T_0$ by a spatially varying displacement across the scene.

\paragraph{Closed-loop agentic paradigm.}
Rather than executing a fixed sequence of operations, we formulate registration as a closed-loop agentic decision process over complete, full-resolution scenes.
Starting from $T_0$ with no access to ground truth, the agent iteratively invokes computation, matching, and visual inspection tools to construct competing candidate mappings $\{T^{(1)}, T^{(2)}, \dots\}$.
At each step, it evaluates candidates using quantitative diagnostics and full-resolution views, updates its hypotheses and evidence ledger in a working notebook, and revises its strategy or discards flawed candidates until the accumulated evidence supports a final mapping $T^*$.

\paragraph{Evaluation contract and deliverables.}
The system prompt encodes no scene-specific hints and prescribes no workflow (\secref{supp:prompt}).
Instead, it specifies an evaluation contract, which we call the \emph{scoring note}, defining what constitutes a valid product: alignment accuracy is judged by the mean error across corresponding features distributed over the whole scene, including slopes and edges; local displacements induced by terrain relief, SAR layover, foreshortening, or orthorectification are part of the true mapping rather than outliers, and non-global shifts should be modeled locally with the field tool; and self-estimated error must rest on checks independent of the fit, such as held-out regions or a second matcher.
When ready, the agent calls \texttt{submit} to validate and finalize four deliverables: (i) the mapping $T$, stored either as a parametric moving-to-reference transform $T^{-1}$ or directly as a dense reference-to-moving sampling field $T$; (ii) the resampled image $I_m\circ T$ on $\Omega_r$; (iii) a self-verification report comprising an \texttt{accept} flag (set only if the agent judges its median error to be at or below careful manual registration), confidence, estimated median error, and failure risk; and (iv) a provenance record of steps taken.
The \texttt{submit} tool checks formatting only and does not measure accuracy; true error is scored externally against hidden manual tie points (\secref{sec:setup}).

\subsection{Visual harness and workstation}\label{sec:harness}

The harness equips the agent with the environment of a remote sensing analyst: a registration workstation, full-resolution visual inspection of any candidate mapping, and a revisable notebook (\figref{fig:harness}).
We build on VISTA~\cite{han2026vista}, a training-free visual harness originally developed for interactive games and puzzles, preserving its lossless visual memory, model-directed inspection, exact pixel readout, history review, and structured working notebook while specializing them for gigapixel geospatial rasters and candidate geometric mappings.
The harness comprises three core tool groups, each illustrated with real calls in \figref{fig:harness}.

\paragraph{Sandboxed workstation and registration toolbox.}
The agent operates in an isolated, offline GPU workstation with read-only task inputs, a shell, a persistent Python kernel, local documentation search, and a live QGIS desktop~\cite{qgis2026qgis} operable through screenshots and clicks.
A command-line registration toolbox (\texttt{regtool}) exposes standard pipeline primitives as modular commands, covering raster inspection and preprocessing, single-scale and coarse-to-fine matching, robust transform estimation with held-out validation, dense displacement fields, warping, tiling, image pyramids, and quality checks.
It wraps 20 matchers across five families: classical detectors (SIFT~\cite{lowe2004distinctive}, ORB~\cite{rublee2011orb}, AKAZE~\cite{alcantarilla2013fast}, BRISK~\cite{leutenegger2011brisk}), sparse learned matchers (LightGlue~\cite{lindenberger2023lightglue} with four feature types and three XFeat~\cite{potje2024xfeat} variants, one of them semi-dense), semi-dense and dense matchers (LoFTR~\cite{sun2021loftr}, RoMa~\cite{edstedt2024roma}, RoMa~v2~\cite{edstedt2026roma}), cross-modal matchers (MINIMA~\cite{ren2025minima} with four backends and RIFT2~\cite{li2023rift2}), and frequency-domain co-registration via AROSICS~\cite{scheffler2017arosics}.
All matchers share a uniform interface (two grayscale images in; correspondences with confidences out), accompanied by a registry describing each matcher's strengths.

\paragraph{Displacement field tool.}
Because a global transform cannot represent terrain-dependent distortion, \texttt{regtool} provides a \texttt{field} command (the \emph{field tool}) that converts correspondences into a dense sampling field.
Each match $i$ pairs a reference location $a_i \in \Omega_r$ with a moving location $b_i \in \Omega_m$.
For a single match set, the tool computes the component-wise median residual displacement $b_i - T_0(a_i)$ at nodes $g_j$ on a regular reference grid and interpolates them bilinearly:
\begin{equation}
  \begin{aligned}
    T(x) &= T_0(x) + \sum_j \beta_j(x)\, d_j ,\\
    d_j &= \operatorname*{med}_{i\in\mathcal{N}_j}\bigl(b_i - T_0(a_i)\bigr) ,
  \end{aligned}
  \label{eq:field}
\end{equation}
where $\beta_j(x)$ are the bilinear weights of the four nodes enclosing $x$, and $\mathcal{N}_j$ contains up to the $n_{\max}$ nearest matches within radius $R$ of $g_j$ (falling back to the $n_{\min}$ nearest matches anywhere in the scene when fewer than $n_{\min}$ lie within $R$).
By default, grid spacing is 32 pixels, $R=48$ pixels, $n_{\max}=64$, and $n_{\min}=12$.
When multiple match sets are supplied, each yields a per-node median and the node takes their weighted average, favoring sets with more numerous, closer, and more consistent matches; any node deviating from its 3$\times$3 neighborhood median by more than three robust standard deviations (and at least 3 pixels) is replaced by that median.
Because the field is driven purely by local correspondences rather than pulled back toward a global prior, its reliability in sparse or discontinuous regions depends directly on match coverage and consistency, which the agent monitors through the accompanying diagnostics and visual checks.
Alongside the field, the tool outputs an uncertainty raster and three cross-validation errors: on randomly held-out matches, on held-out spatial blocks, and across match sets (predicting one matcher's correspondences from the others).
Grid spacing, $R$, $n_{\min}$, $n_{\max}$, and the choice of match sets are left to the agent.

\paragraph{Lossless visual memory.}
Adapted from VISTA, our \emph{visual memory} archives every tool-generated image at full fidelity so it remains addressable throughout the episode.
The \texttt{inspect} tool renders up to eight views per call in original pixels from five sources: the reference image, the SAR image, SAR warped by any candidate transform, a checkerboard overlay, or a magenta-over-green blend; it can also reopen any earlier archived image.
Small crops are enlarged without smoothing up to 1,024 pixels, large regions are downsampled by averaging, and every view reports the exact display-to-source pixel mapping.
Complementing \texttt{inspect}, \texttt{read\_pixels} returns exact pixel values on a sample grid, \texttt{history} indexes prior calls and images, and \texttt{write\_working}/\texttt{read\_working} maintain a revisable notebook of up to 16,384 characters.
Following VISTA, the prompt instructs the agent to state what question each view is meant to settle, track evidence for and against each candidate in its notebook, and submit only when evidence converges on one candidate.

\paragraph{Modularity and generality.}\label{sec:general}
Nothing in this architecture is tied to a specific LLM, matcher, or sensor pair.
Any tool-calling multimodal LLM can serve as the agent under the same prompt and toolset.
Any new matcher integrates via a lightweight adapter to the common interface and a single registry entry without retraining; the agent decides from scene evidence whether to invoke or combine it, and can even implement missing methods in Python (\secref{sec:usage}).
Finally, although we evaluate on optical--SAR imagery as a notoriously demanding testbed~\cite{jiang2021review,zhang2025multi,han2026multi}, the framework itself requires only two georeferenced images of the same area. Aside from a few SAR-specific options (speckle filtering, display despeckling, and a terrain-distortion clause in the scoring note and field documentation), it transfers directly to other multimodal remote sensing registration tasks.

%% file: sections/04_experiments.tex
\section{Experiments}
\label{sec:experiments}

\subsection{Experimental setup}
\label{sec:setup}

\begin{figure*}[tp]
\centering
\includegraphics[width=\textwidth]{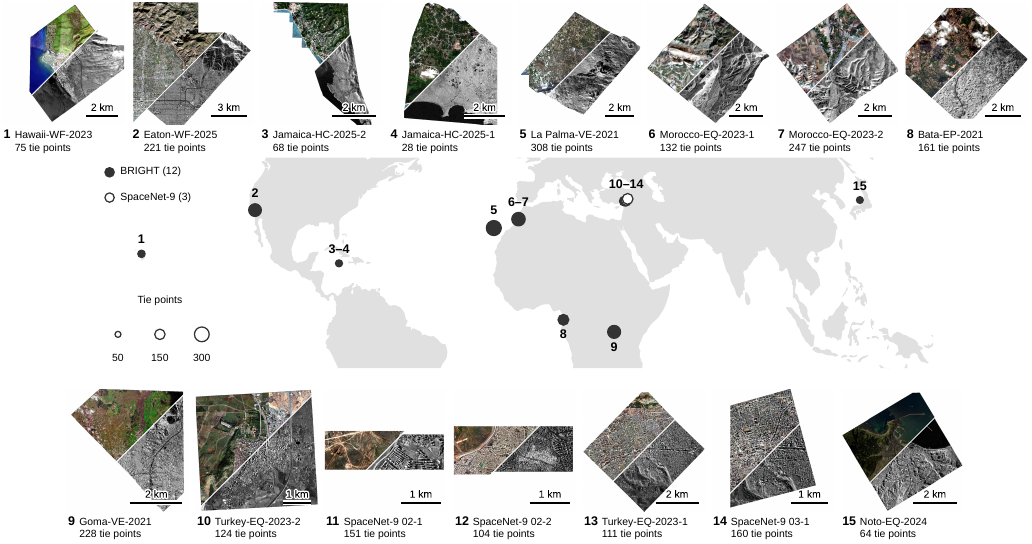}
\caption{\textbf{Fifteen full optical--SAR scenes from two disaster datasets.}
Each tile shows the optical image (upper left) and the SAR placed by its georeferencing (lower right).}
\label{fig:data}
\end{figure*}

\paragraph{Data.}
We evaluate on 15 complete sub-meter scenes from two public disaster datasets across eight countries (\figref{fig:data}; \secref{sec:downstream}): 12 from BRIGHT~\cite{chen2025bright,chen2026advancing}, spanning nine events (earthquakes, volcanic eruptions, wildfires, a hurricane, and an explosion), and 3 from SpaceNet-9~\cite{hansch2026spacenet} covering the 2023 Turkey earthquakes.
Each scene pairs a post-event SAR image with a pre-event optical image as delivered by the providers rather than pre-aligned patches, so every method starts from real georeferencing error.
Optical references have 0.31--0.35~m pixels and 10,155 to 32,984 pixels on the longer side, covering 3 to 86~km$^2$ (5.08 gigapixels in total); SAR images have 0.31--0.96~m pixels (4.79 gigapixels).
Delivered georeferencing leaves a pooled mean error of 49.4\px{} (15.5~m), ranging from 13.8\px{} to 276.1\px{} per scene, and this misalignment is non-global: even fitted to all tie points, the best of five global models leaves a pooled RMSE of 34.9\px{}, compared with 20.6\px{} for local interpolation (\secref{supp:misreg}).

\paragraph{Ground truth and metrics.}
Each scene contains manual optical--SAR tie points, 2,182 in total (28 to 308 per scene), hidden from every method and accessed only by an external scorer outside the sandbox.
For tie point $k$ with reference coordinate $p_k$ and annotated SAR coordinate $q_k$, the scorer maps $p_k$ through $T$ and evaluates
\begin{equation}
  E_k = s\,\bigl\lVert T(p_k) - q_k \bigr\rVert_2 ,
\end{equation}
where $s$ converts SAR pixels to optical pixels so that all errors are reported in optical pixels (1\px{} $=$ 0.31--0.35~m).
We report pooled mean error, median error, root-mean-square error (RMSE), and the share of tie points within $\tau$ pixels (Acc@$\tau$ for $\tau\in\{5,10\}$), so that scenes with more tie points carry proportionally higher weight.
A registration is marked \emph{invalid} if it delivers no usable mapping or if its mean error on the scene exceeds that of georeferencing alone by more than 1\px{}; invalid registrations are still scored at every tie point and included in all metrics.
Uncertainty intervals are 95\% confidence intervals from a two-stage bootstrap resampling scenes and then tie points (\secref{supp:stats}); a difference is termed \emph{significant} when its interval excludes zero.

\begin{table*}[tp]
\centering
\caption{\textbf{Accuracy over 15 full scenes and 2,182 hidden tie points.}
Mean, median and RMSE in optical pixels unless marked m; Acc@$\tau$, share of tie points within $\tau$ pixels. Invalid, registrations with no usable mapping or a mean error more than 1\px{} above georeferencing. $\ddagger$,~added after a validation scene.}
\label{tab:main}
\footnotesize
\setlength{\tabcolsep}{0pt}
\begin{tabular*}{\textwidth}{@{\extracolsep{\fill}}llrrrrrrr@{}}
\toprule
& Method & Mean $\downarrow$ & Mean (m) $\downarrow$ & Median $\downarrow$ & Acc@5 $\uparrow$ & Acc@10 $\uparrow$ & RMSE $\downarrow$ & Invalid \\
\midrule
No registration & Georeferencing only & 49.4 & 15.50 & 24.2 & 6.8\% & 17.1\% & 78.8 & 0/15 \\
\midrule
\multirow{2}{*}{Deep models} & FHReg, released weights & 50.6 & 15.87 & 25.3 & 6.9\% & 17.2\% & 79.6 & 2/15 \\
 & MINIMA-RoMa, one affine (best of six) & 42.7 & 13.38 & 20.5 & 10.3\% & 26.4\% & 68.8 & 5/15 \\
\midrule
\multirow{4}{*}{\shortstack[l]{Fixed pipelines,\\same tools}} & Fixed (MINIMA-XoFTR) & 31.2 & 9.98 & 18.1 & 15.1\% & 32.5\% & 55.5 & 4/15 \\
 & Fixed (fused) & 39.2 & 12.18 & 7.1 & 35.5\% & 61.3\% & 109.0 & 2/15 \\
 & Fixed (fused, filtered)$\ddagger$ & 41.1 & 12.77 & 7.1 & 35.4\% & 61.8\% & 116.5 & 2/15 \\
 & Fixed (MINIMA-RoMa) & 42.2 & 13.15 & 7.3 & 34.8\% & 60.3\% & 116.9 & 2/15 \\
\midrule
Uses ground truth & Tie-point interpolation (leave-one-out TPS) & 13.8 & 4.45 & 8.8 & 28.5\% & 54.9\% & 20.6 & 0/15 \\
\midrule
\multirow{4}{*}{\shortstack[l]{LLM agents,\\our framework}} & \gpt{} & 10.6 & 3.38 & 6.8 & 38.0\% & 67.1\% & 19.0 & 0/15 \\
 & \opus{} & 11.9 & 3.83 & 7.6 & 32.1\% & 61.5\% & 21.6 & 0/15 \\
 & \gemini{} & 14.7 & 4.73 & 8.8 & 27.0\% & 55.3\% & 24.7 & 0/15 \\
 & \qwen{} & 15.8 & 5.02 & 7.7 & 32.4\% & 60.5\% & 32.9 & 0/15 \\
\bottomrule
\end{tabular*}
\end{table*}

\paragraph{Baselines.}
\emph{Georeferencing only} applies no registration ($T=T_0$).
\emph{Deep matchers with one affine per scene} evaluate six matchers (MINIMA-RoMa, MINIMA-LoFTR, MINIMA-XoFTR, MINIMA-LightGlue~\cite{ren2025minima}, RoMa~\cite{edstedt2024roma}, and SuperPoint+\allowbreak LightGlue~\cite{detone2018superpoint,lindenberger2023lightglue}) under identical settings: a coarse pass on downsampled images, a native-resolution fine pass on the eight tiles with the most matches, and one scene-wide affine estimated via MAGSAC++~\cite{barath2020magsac}; we report the strongest of the six, MINIMA-RoMa.
\emph{A learned registration network}, FHReg~\cite{yan2026ultra}, is run with its released weights on fixed 512-pixel tiles.
\emph{Fixed pipelines} chain the same framework tools without an LLM or per-scene decisions, isolating the contribution of the agent from that of the toolbox: Fixed (MINIMA-RoMa), Fixed (MINIMA-LoFTR), and Fixed (MINIMA-XoFTR) match all tiles coarse to fine and build a dense field using default \texttt{field} settings; Fixed (fused) pools all three match sets into one field; Fixed (fused, rematched) rematches against that field to build a refined field; Fixed (AROSICS) runs AROSICS~\cite{scheffler2017arosics}; Fixed (RIFT2) builds a field from RIFT2~\cite{li2023rift2} matches; and three filtered variants (marked~$\ddagger$) add a confidence filter on MINIMA-RoMa matches (\secref{supp:baselines}).
Finally, \emph{tie-point interpolation} probes what the annotations themselves support via leave-one-out thin-plate spline (TPS)~\cite{bookstein1989principal} interpolation, fitting a TPS to all other tie points in a scene and scoring at the held-out point.
Unlike all other methods, it uses ground-truth annotations; dense-correspondence methods can still surpass it because the sparse spline cannot fully track local displacement between tie points.

\paragraph{Models and budgets.}
We run four frontier models once per scene under identical prompts, tools, and budgets at high reasoning effort: \gpt{}, \opus{}, \gemini{}, and \qwen{} (exact snapshots in \secref{supp:prompt}).
Each run is capped at \$18 in API cost, 250 tool calls, three hours, and a 700,000-token context window; no run reached any limit.

\subsection{Main results}
\label{sec:main}

\begin{figure*}[tp]
\centering
\includegraphics[width=\textwidth]{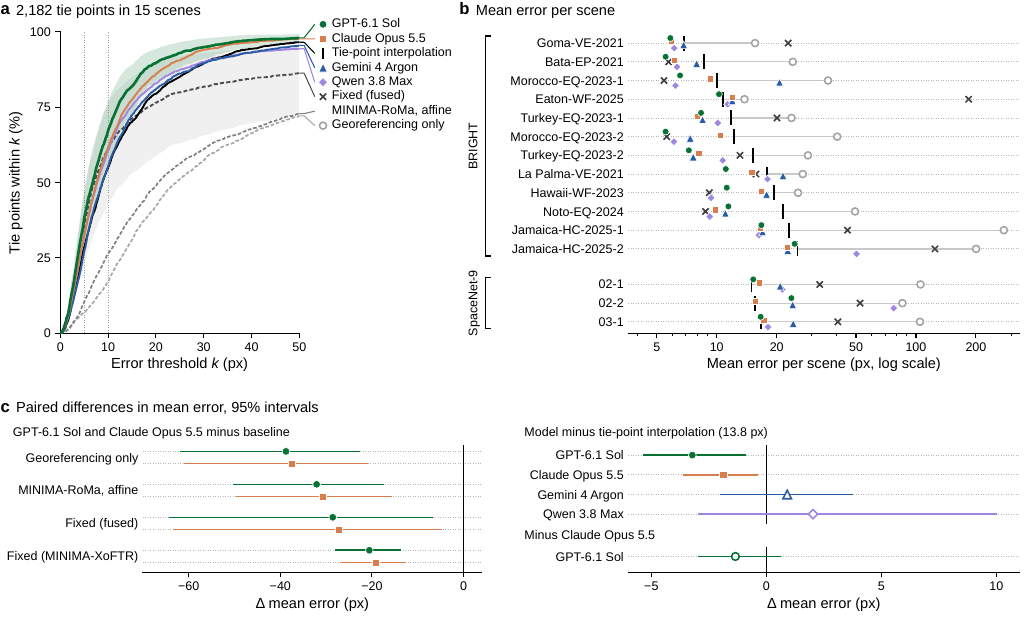}
\caption{\textbf{Agents from four vendors improve every scene, and the two best have a lower mean error than tie-point interpolation.}
\panel{a},~Share of tie points within $k$ pixels, with 95\% confidence bands.
\panel{b},~Mean error per scene: the agents improve all of them, Fixed (fused) worsens two.
\panel{c},~Paired differences in mean error; open markers, intervals that include zero.}
\label{fig:main}
\end{figure*}

\tabref{tab:main} and \figref{fig:main} summarize registration accuracy across all 15 scenes.

\paragraph{Every agent improves every scene.}
Within our framework, all four models reduce the pooled georeferencing error by 68\% to 79\%, from 49.4\px{} down to 10.6\px{} for \gpt{}, 11.9\px{} for \opus{}, 14.7\px{} for \gemini{}, and 15.8\px{} for \qwen{}.
Every one of the 60 agent runs improves over its scene's delivered georeferencing, by 10\% to 94\% (\figref{fig:main}\panel{b}), so none is invalid.
\gpt{} lowers pooled mean error by 38.8\px{} \ci{22.6}{61.9} and increases Acc@10 by 50.0 percentage points \ci{38.4}{61.0}.

\paragraph{Fixed deep models stall near initial alignment.}
The best single-affine matcher, MINIMA-RoMa, reaches 42.7\px{}, improving nine scenes by more than 1\px{} while degrading five by more than 1\px{}.
FHReg with its released weights leaves pooled error essentially unchanged (50.6 vs.\ 49.4\px{}).
A single affine transform cannot absorb spatially varying terrain displacement (\secref{supp:misreg}), and the other five matchers fail outright on several scenes, pushing their pooled errors to 92\px{} or higher.

\paragraph{Identical-tool pipelines fail on hard scenes.}
Fixed pipelines built from the same toolbox achieve median errors close to the agents (Fixed (fused) and Fixed (fused, filtered)$\ddagger$: 7.1\px{}; \gpt{}: 6.8\px{}) and track the agents closely at tight error thresholds (\figref{fig:main}\panel{a}), confirming that the underlying toolbox is strong.
However, they fail severely on challenging scenes: both fused pipelines yield mean errors of 39.2 and 41.1\px{}, RMSEs of 109.0 and 116.5\px{}, and two invalid registrations each (\tabref{tab:main}).
Every fixed pipeline degrades at least one scene relative to georeferencing (invalid on 1 to 15 of 15 scenes); notably, Fixed (fused) worsens the two scenes with the best initial alignment, Eaton-WF-2025 (13.8 to 183.8\px{}) and Goma-VE-2021 (15.6 to 22.8\px{}).
Fixed (MINIMA-XoFTR) attains the lowest mean error among fixed pipelines (31.2\px{}) but a high median of 18.1\px{}.
All four agents achieve significantly lower mean error than every fixed pipeline (\tabref{tab:paired} details the two strongest).
Relative to Fixed (fused), \gpt{} reduces mean error by 28.6\px{} \ci{6.6}{64.4} at virtually the same median ($-$0.3\px{} \ci{$-$4.7}{0.7}): the agents win by avoiding catastrophic failure.
\secref{sec:case} shows one such scene in detail.

\paragraph{Top agents surpass tie-point interpolation.}
Leave-one-out TPS interpolation scores 13.8\px{} across the hidden tie points (\figref{fig:main}\panel{c}).
\gpt{} lowers mean error by 3.2\px{} \ci{0.9}{5.3} and \opus{} by 1.9\px{} \ci{0.4}{3.6} relative to this ground-truth baseline, with \gpt{} also raising Acc@10 by $+$12.2 percentage points \ci{4.1}{19.4}.
\gemini{} and \qwen{} do not differ significantly from tie-point interpolation ($+$0.9\px{} \ci{$-$2.0}{3.8} and $+$2.0\px{} \ci{$-$3.0}{10.0}).
In RMSE, which is dominated by tail errors, the two leading agents and tie-point interpolation are comparable (19.0, 21.6, and 20.6\px{}).
Because the agents' fields draw on hundreds of thousands of correspondences (\secref{sec:usage}), they capture local terrain displacements between tie points that a sparse annotation spline cannot.
All paired comparisons are reported in \secref{supp:paired}.

\subsection{Models, cost and time}
\label{sec:models}

\begin{figure}[t]
\centering
\includegraphics[width=\columnwidth]{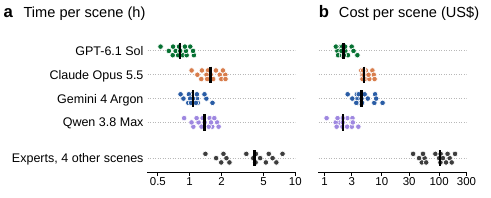}
\caption{\textbf{An agent registers a scene in about an hour for a few dollars, without human time.}
\panel{a},~Wall-clock time of each agent run (15 scenes per model) and active working time of four experts who registered four other scenes by hand.
\panel{b},~API cost of the agents and the experts' time at 4,000 JPY per hour (160 JPY per US\$). Black ticks, medians.}
\label{fig:effort}
\end{figure}

\gpt{} and \opus{} lead overall, with a non-significant difference between them ($-$1.3\px{} \ci{$-$3.0}{0.6}).
The three SpaceNet-9 scenes, which combine oblique optical views with strong SAR speckle, are the hardest for every model (16.5 to 34.1\px{}, versus 8.9 to 12.8\px{} on BRIGHT; \tabref{tab:models}).
Per scene, API costs average \$2.29 to \$5.43 and wall-clock runtimes average 50 to 98 minutes, with no human time spent (\figref{fig:effort}).
For comparison, four experts who registered four other scenes of comparable size by hand logged 1.4 to 7.6 hours of active work per scene, 4.0 hours on average; at 4,000 JPY per hour this is US\$99 per scene (at 160 JPY per US\$), 18 to 43 times the mean API cost of an agent.
The models also exhibit distinct execution profiles: \gpt{} spends 76\% of its wall-clock time in model inference while dispatching matching jobs in the background, whereas \opus{} spends 67\% in serial tool execution, indicating that runtime can shrink directly with faster inference and parallelized GPU matching.
All 60 main runs worked exclusively through the programmatic toolbox without invoking the QGIS desktop (\secref{sec:ablations}).

\begin{table}[t]
\centering
\caption{\textbf{Four models in the same framework.}
Mean error (px) and Acc@10 on the 12 BRIGHT and the 3 SpaceNet-9 scenes; mean cost (US\$), time (minutes) and tool calls per scene.}
\label{tab:models}
\footnotesize
\setlength{\tabcolsep}{0pt}
\begin{tabular*}{\columnwidth}{@{\extracolsep{\fill}}lrrrrrrr@{}}
\toprule
& \multicolumn{2}{c}{BRIGHT} & \multicolumn{2}{c}{SpaceNet-9} & \multicolumn{3}{c}{Per scene} \\
\cmidrule(lr){2-3}\cmidrule(lr){4-5}\cmidrule(l){6-8}
Model & Mean & Acc@10 & Mean & Acc@10 & Cost & Time & Calls \\
\midrule
\gpt{} & 8.9 & 74.3\% & 17.9 & 36.6\% & 2.29 & 50 & 88 \\
\opus{} & 10.9 & 66.8\% & 16.5 & 39.0\% & 5.43 & 98 & 103 \\
\gemini{} & 12.8 & 61.0\% & 22.9 & 31.3\% & 5.16 & 68 & 96 \\
\qwen{} & 11.5 & 68.0\% & 34.1 & 28.7\% & 2.34 & 84 & 86 \\
\midrule
Tie-point interp. & 13.3 & 58.3\% & 15.8 & 40.5\% & -- & -- & -- \\
\bottomrule
\end{tabular*}
\end{table}

\subsection{Robustness}
\label{sec:robustness}

\begin{table}[t]
\centering
\caption{\textbf{Stress test with injected non-rigid distortion.}
Mean error (px) over three warped scenes (452 tie points) by the maximum amplitude $A$ of the injected field; $A=1$ controls for resampling. }
\label{tab:stress}
\footnotesize
\setlength{\tabcolsep}{4pt}
\begin{tabular}{@{}lrrrr@{}}
\toprule
& Original & $A=1$ & $A=30$ & $A=100$ \\
\midrule
Georeferencing only & 51.9 & 51.9 & 53.0 & 66.5 \\
Fixed (MINIMA-RoMa) & 30.8 & 25.5 & 30.1 & 18.3 \\
Fixed (MINIMA-XoFTR) & 34.0 & 28.6 & 29.6 & 36.3 \\
Fixed (fused) & 27.1 & 20.8 & 21.7 & 16.6 \\
Tie-point interpolation & 12.4 & 12.4 & 12.4 & 13.1 \\
\gpt{} & 10.5 & 9.2 & 9.0 & 9.5 \\
\bottomrule
\end{tabular}
\end{table}

\paragraph{Stronger non-rigid distortion.}
To test robustness beyond natural scene distortion, we warp the SAR images of three scenes (Goma-VE-2021, Noto-EQ-2024, and SpaceNet-9 03-1; 452 tie points) with a smooth random displacement field of maximum amplitude $A=30$ or $100$ SAR pixels and evaluate on the warped tie points.
The injected displacement averages 10--13 ($A=30$) and 32--42 ($A=100$) reference pixels at the tie points, of which a single affine removes only 9--15\% of the variance; an $A=1$ warp controls for resampling.
\gpt{} remains stable at 10.5, 9.0, and 9.5\px{} across the original, $A=30$, and $A=100$ settings, matching the stability of tie-point interpolation (12.4, 12.4, and 13.1\px{}) while georeferencing degrades from 51.9 to 66.5\px{} (\tabref{tab:stress}).
Resampling alone ($A=1$), rerun in December 2026 with the code frozen for this paper, leaves \gpt{} nearly unchanged: 9.2\px{}, against 8.8\px{} for the same code on the original scenes.
In contrast, the fixed pipelines remain both less accurate and erratic under resampling and warping: resampling alone ($A=1$) shifts Fixed (MINIMA-RoMa) from 30.8 to 25.5\px{} and Fixed (fused) from 27.1 to 20.8\px{}, and errors fluctuate non-monotonically at $A=30$ and $A=100$, reflecting high sensitivity to resampling-induced speckle smoothing and tile-level matching shifts.

%% file: sections/05_ablations.tex
\subsection{Ablations}
\label{sec:ablations}

\begin{figure*}[tp]
\centering
\includegraphics[width=\textwidth]{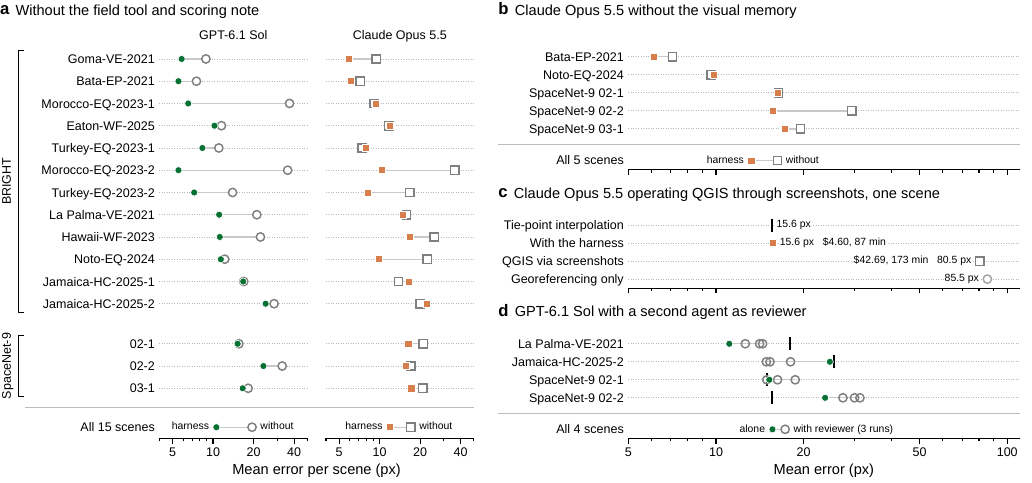}
\caption{\textbf{Ablations: removing the field tool and the scoring note costs 5 to 9 pixels; neither a GUI nor a reviewer agent helps.}
\panel{a},~Without the field tool and the scoring note, both models do worse on most scenes.
\panel{b},~Without the visual memory, the error on one of five scenes nearly doubles.
\panel{c},~Operating QGIS through screenshots barely improves on the georeferencing, at nine times the cost.
\panel{d},~A second agent as reviewer does not lower the error.}
\label{fig:ablations}
\end{figure*}

To isolate the contribution of each harness component, we remove or replace individual modules while holding the model snapshot and reasoning effort fixed (\figref{fig:ablations}).
Unless noted otherwise, each ablation uses one run per scene under the same budgets as the main experiments.

\paragraph{Field tool and scoring note save 5--9\px{}.}
Because the scoring note explicitly refers to \texttt{regtool field}, removing the field tool requires removing its documentation and the scoring note together to avoid dangling instructions; this ablation therefore measures their combined effect.
Without them, pooled mean error increases from 10.6 to 19.5\px{} for \gpt{} (worsening all 15 scenes) and from 11.9 to 17.1\px{} for \opus{} (worsening 10 of 15; \tabref{tab:nofield}, \figref{fig:ablations}\panel{a}), while Acc@10 drops from 67.1\% to 44.8\% and from 61.5\% to 50.8\%, respectively.
Although the agents coded custom dense fields on 7 (\gpt{}) and 8 (\opus{}) of the 15 scenes, they fell back to an affine, polynomial, or TPS transform on the rest.
The steepest drops occurred when a single affine was submitted on scenes dominated by coherent local deformation: on Morocco-EQ-2023-2, both models submitted an affine and ended at 36\px{}, versus 5.5 and 10.4\px{} with the full harness (where 59 of 60 submissions are dense fields).

\begin{table}[t]
\centering
\caption{\textbf{Without the field tool and the scoring note.}
$\Delta$, full harness minus ablation, with 95\% interval; Acc@10 in \%. Scenes, better / worse with the full harness.}
\label{tab:nofield}
\footnotesize
\setlength{\tabcolsep}{0pt}
\begin{tabular*}{\columnwidth}{@{\extracolsep{\fill}}lrrrrrr@{}}
\toprule
& \multicolumn{3}{c}{Mean error (px)} & \multicolumn{2}{c}{Acc@10} & \\
\cmidrule(lr){2-4}\cmidrule(lr){5-6}
Model & full & w/o & $\Delta$ & full & w/o & Scenes \\
\midrule
\gpt{} & 10.6 & 19.5 & $-$8.9 \ci{$-$15.6}{$-$3.3} & 67.1 & 44.8 & 15/0 \\
\opus{} & 11.9 & 17.1 & $-$5.2 \ci{$-$11.0}{$-$1.1} & 61.5 & 50.8 & 10/5 \\
\bottomrule
\end{tabular*}
\end{table}

\begin{figure*}[tp]
\centering
\includegraphics[width=\textwidth]{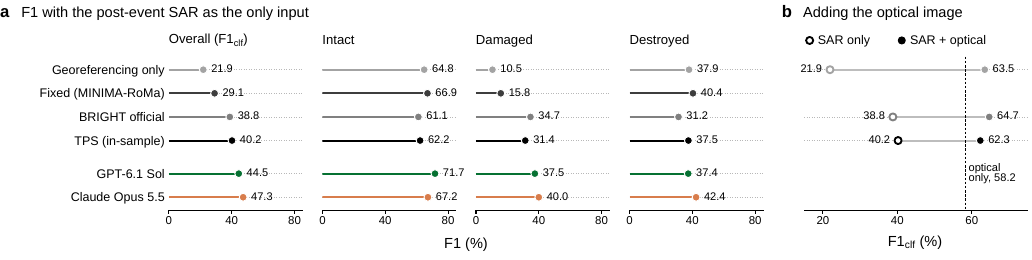}
\caption{\textbf{Agent registration roughly doubles the F1 score of damage classification from SAR alone.}
\panel{a},~F1 with SAR as the only input, overall (F1$_\mathrm{clf}$) and per class.
\panel{b},~With the pre-event optical image added, the registrations tested perform alike.}
\label{fig:downstream}
\end{figure*}

\paragraph{Visual memory matters most on the hardest scene.}
We reran \opus{} on five scenes without the visual memory (\texttt{inspect}, \texttt{read\_pixels}, \texttt{history}, and the notebook), keeping the toolbox, field tool, prompt, and budgets unchanged.
Because the agent could still open image files it rendered itself, this ablation isolates the incremental value of structured, lossless visual memory rather than visual access altogether.
Pooled over the five scenes, mean error rises from 13.2 to 16.2\px{} ($+$3.0\px{} \ci{$-$0.7}{8.3}).
Most of the degradation stems from the hardest scene, SpaceNet-9 02-2, where error nearly doubles (15.6 to 29.3\px{}), whereas the remaining four scenes shift by $-$0.2 to $+$2.3\px{} (\figref{fig:ablations}\panel{b}).

\paragraph{QGIS via screenshots lags far behind.}
An agent can also register imagery like a human GUI operator by viewing the QGIS desktop through screenshots, clicking ground control points in the Georeferencer, and fitting a transform.
We tested this mode once with \opus{} on SpaceNet-9 02-2 under expanded budgets (\$50, 400 tool calls, and four hours).
Over roughly three hours (325 GUI actions, \$42.69), the agent placed 8 control points, judged its own fit unreliable, and barely improved over delivered georeferencing (80.5 vs.\ 85.5\px{}).
With our harness, the same model matched tie-point interpolation on this scene (15.6\px{} for both) using 1.05 million automatic correspondences at roughly one-ninth the cost (\$4.60, 87 minutes; \figref{fig:ablations}\panel{c}).

\paragraph{A reviewer agent adds no gain.}
We further tested a two-agent review loop in which \gpt{} registers a scene and Claude Sonnet 5.5 inspects the submission in a fresh context, measures alignment with its own tools, and files structured findings (region, severity, and measured offset).
If revisions are requested, \gpt{} performs one revision pass followed by a second review, sharing the single-agent budget.
Across four hard scenes with three runs each, this pair does not outperform \gpt{} alone (\figref{fig:ablations}\panel{d}): seven of 12 reviews requested revisions, yet average error remained unchanged.
Most flagged issues involved local field folds that sparse tie points rarely sample, and the flagged regions covered 10\% of scene area while capturing only 13\% of the worst tie points, comparable to random regions of equal size.
An effective reviewer would therefore require independent evidence beyond what the registering agent already sees.

%% file: sections/06_downstream.tex
\subsection{Downstream application: building damage from SAR}
\label{sec:downstream}

To test whether registration gains carry over to a real downstream task, we evaluate on the building damage mapping benchmark of BRIGHT~\cite{chen2025bright,chen2026advancing}, which classifies every pixel as background, intact, damaged, or destroyed.
We train its UNet baseline~\cite{ronneberger2015unet} from scratch on the 12 BRIGHT scenes once per registration condition, using three spatial folds of 5$\times$5-tile blocks so no training tile touches a test tile, and pool metrics across all 1,990 test tiles.
Only the post-event SAR registration varies across runs; F1$_\mathrm{clf}$ denotes the harmonic mean of F1 across the intact, damaged, and destroyed classes.

\begin{figure*}[tp]
\centering
\includegraphics[width=\textwidth]{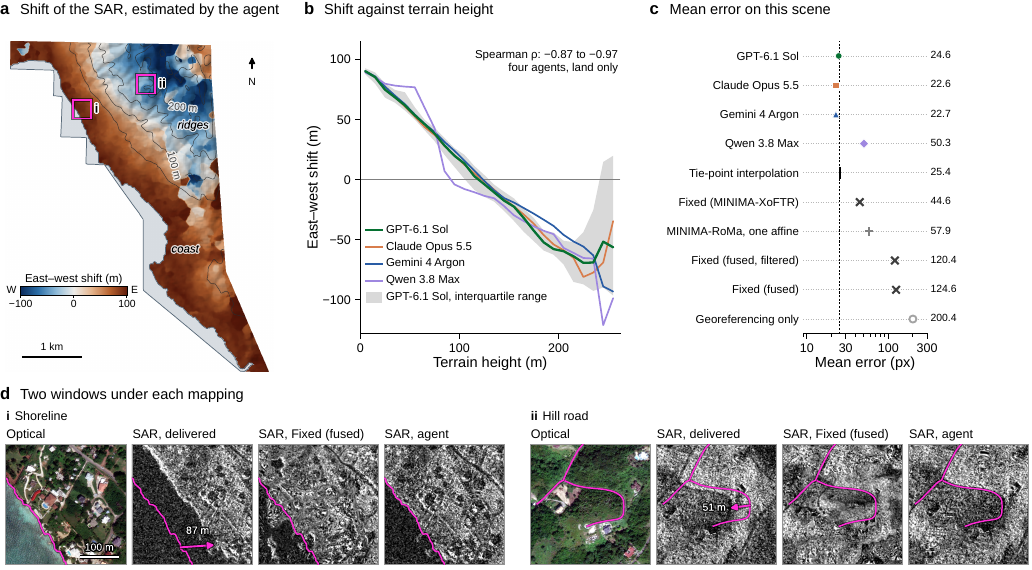}
\caption{\textbf{A misregistration that reverses with terrain height} (Hurricane Melissa, Jamaica, 2025).
\panel{a},~East--west shift of the delivered SAR, estimated by \gpt{}: east at the coast, west on the ridges.
\panel{b},~In the fields of all four agents, the shift falls with terrain height.
\panel{c},~Mean error on this scene: three agents end below tie-point interpolation, the fixed pipelines well above.
\panel{d},~A shoreline and a hill road under each mapping (magenta, traced on the optical image): Fixed (fused) distorts the SAR in both, the agent aligns it.}
\label{fig:case}
\end{figure*}

\paragraph{Agent registration roughly doubles SAR-only F1.}
Evaluating with post-event SAR as the sole input directly tests whether radar damage signatures align with true building footprints.
In this setting, both agent registrations roughly double F1$_\mathrm{clf}$ relative to delivered georeferencing (44.5 for \gpt{} and 47.3 for \opus{}, versus 21.9; \figref{fig:downstream}\panel{a}), driven primarily by the damaged class, whose F1 jumps from 10.5 to 37.5 and 40.0.
Both exceed the official BRIGHT registration (38.8), an in-sample TPS fitted to all manual tie points (40.2), and Fixed (MINIMA-RoMa) (29.1).
Retraining with a second random seed shifts F1$_\mathrm{clf}$ by up to 4.6 points, far smaller than the gain over georeferenced SAR though comparable to the differences among registered inputs.
When the pre-event optical image is also supplied, the three registrations tested in that setting (official, TPS, and georeferencing only) perform similarly (F1$_\mathrm{clf}$ 62.3 to 64.7, versus 58.2 with optical alone; \figref{fig:downstream}\panel{b}), confirming that the optical image already localizes buildings and that accurate registration matters most when damage attribution relies on SAR alone.

%% file: sections/07_analysis.tex
\section{What the agent adds}
\label{sec:analysis}

Fixed pipelines draw on the same toolbox and field tool as the agents, yet degrade scenes that the agents register accurately.
This section examines what the agents do differently, focusing on what they perceive in the images and how they act on it, first in one scene in detail and then across all runs.

\subsection{Case study: Hurricane Melissa, Jamaica}
\label{sec:case}

The scene (Jamaica-HC-2025-2) covers 4.5 by 5.5~km of southwest Jamaica (about 10~km$^2$ of valid optical data), rising from a coastal town at sea level to forested ridges at 274~m.
It has the second largest initial error, 200.4\px{} (61~m) across 68 tie points.
Although a global transform captures 93\% of the initial mean squared error (\secref{supp:misreg}), a single affine still leaves 57.9\px{}, compared with 24.7\px{} on the adjacent Jamaica-HC-2025-1, which has the largest initial error.
Here, \gpt{}, \opus{}, and \gemini{} reach 22.6 to 24.6\px{}, outperforming tie-point interpolation (25.4\px{}), while \qwen{} ends at 50.3\px{}; by contrast, the best fixed pipeline, Fixed (MINIMA-XoFTR), reaches 44.6\px{}, and Fixed (fused) and Fixed (fused, filtered) degrade to 124.6\px{} and 120.4\px{} (\figref{fig:case}\panel{c}).

\begin{figure*}[tp]
\centering
\includegraphics[width=\textwidth]{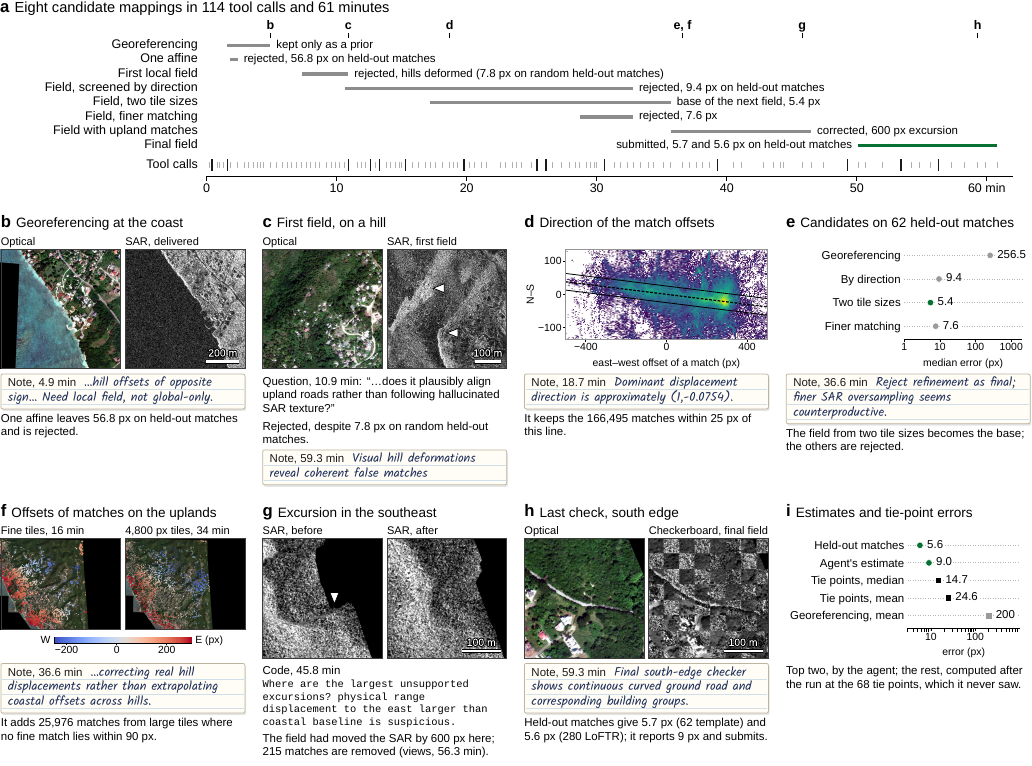}
\caption{\textbf{Inside one registration} (\gpt{}, Hurricane Melissa, Jamaica, 2025).
\panel{a},~Eight candidate mappings over 61 minutes; four are rejected, the last is submitted.
\panel{b}--\panel{h},~What the agent saw at seven moments, what it noted and what it did next.
\panel{i},~Its error estimates against the errors at the hidden tie points, computed after the run.}
\label{fig:trace}
\end{figure*}

\paragraph{Agents recover real terrain-driven displacement.}
Without access to any elevation data, all four agents recover displacement fields that closely track real terrain height from the Copernicus DEM~\cite{esa2022copernicus} (\figref{fig:case}\panel{a},\,\panel{b}).
Over land, the delivered SAR is shifted roughly 90~m east at the shore and 45 to 80~m west at 200 to 240~m elevation: the east--west shift varies nearly linearly with height (Spearman's $\rho$ between $-0.87$ and $-0.97$; slope 0.65 to 0.77~m per meter of height; sign reversal at 129 to 136~m), whereas the north--south component remains small (within 15~m over 90\% of land in three of four fields).
This pattern is not a regional tilt: after removing a linear plane in image coordinates from both shift and elevation, $\rho$ remains $-0.56$ to $-0.82$ for the agents, versus $-0.32$ for Fixed (fused) and $-0.35$ for Fixed (fused, filtered).
Physically, a unidirectional shift linear in elevation arises when SAR is projected onto a constant-height surface rather than onto terrain, because radar range depends on target height.
The adjacent, nearly flat Jamaica-HC-2025-1 (median elevation 11~m) confirms this mechanism: \gpt{} estimates a nearly uniform 94~m east shift (10th to 90th percentile: 80 to 104~m; \figref{fig:teaser}\panel{a}), which a single affine largely removes (276.1 to 24.7\px{}).
Across land on Jamaica-HC-2025-2, the fields of \opus{}, \gemini{}, and \qwen{} agree with \gpt{} within medians of 19, 21, and 46\px{}, respectively.

\paragraph{Why the fixed pipelines fail.}
Fixed-pipeline fields follow the broad trend on average but suffer severe local errors: over land, Fixed (fused) departs from \gpt{} by a median of 128\px{} (90th percentile 377\px{}) and visibly distorts the SAR in both windows of \figref{fig:case}\panel{d}.
Its own cross-validation flags this breakdown (block median 160.8\px{}, cross-set median 413.9\px{}), yet a fixed pipeline has no mechanism to act on the warning.
By contrast, the agents diagnose this elevation-dependent shift and act on failed visual and quantitative checks, as we trace step by step next (\secref{sec:trace}).

\subsection{Inside one registration}
\label{sec:trace}

\figref{fig:trace} follows \gpt{} through Jamaica-HC-2025-2, linking what the agent inspected to what it inferred and executed next.

\begin{figure*}[tp]
\centering
\includegraphics[width=\textwidth]{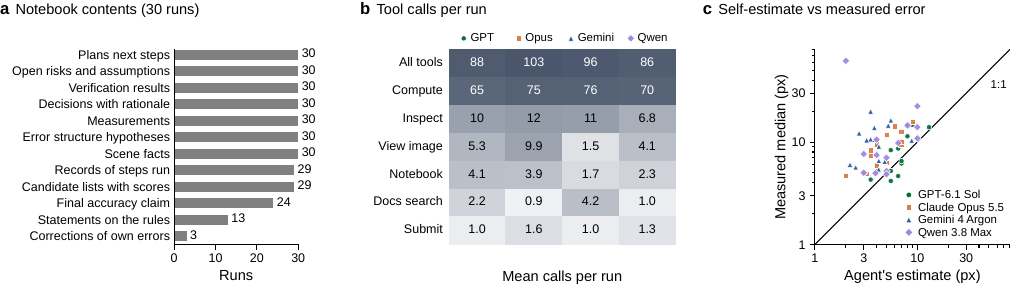}
\caption{\textbf{How the agents work across runs.}
\panel{a},~What the 30 notebooks of \gpt{} and \opus{} record.
\panel{b},~Mean tool calls per run: computation dominates.
\panel{c},~Self-estimated against measured median error: 54 of the 60 estimates are too low.}
\label{fig:runs}
\end{figure*}

\paragraph{From a prior to a screened field.}
Within five minutes, the agent probed the georeferencing with coarse matches, noted \emph{``hill offsets of opposite sign''}, and rejected a global affine whose held-out median error was 56.8\px{} (\figref{fig:trace}\panel{b}).
Its first dense field, built at minute~7 from tiled matches filtered only for local consistency, scored 7.8\px{} on random held-out matches but 26.2\px{} on held-out spatial blocks; inspecting a hill crop at minute~11 revealed smeared texture, and the agent rejected the field (\figref{fig:trace}\panel{c}).
In parallel, it plotted match offsets, fitted a single dominant displacement direction, and retained only the 166,495 matches within 25\px{} of that line (\figref{fig:trace}\panel{d}).

\paragraph{Independent checks and upland refinement.}
Next, the agent constructed 62 oriented-gradient template matches withheld from every fit to score competing candidates: 256.5\px{} for georeferencing, 9.4\px{} for the direction-screened field, 5.4\px{} for a field confirmed across two tile sizes, and 7.6\px{} for a finer-matching candidate, which it rejected (\figref{fig:trace}\panel{e}).
Because fine matches were sparse on forested hills, it supplemented the uplands with 25,976 matches from 4,800-pixel tiles capturing their opposite-sign shift (\figref{fig:trace}\panel{f}).
When the resulting field introduced a 600\px{} excursion in the southeast, the agent localized the anomaly, judged it physically implausible, and pruned 215 offending matches (\figref{fig:trace}\panel{g}).
After a final round of checks yielding medians of 5.7\px{} (62 template matches) and 5.6\px{} (280 LoFTR matches), it reported an estimated median error of 9\px{} and submitted (\figref{fig:trace}\panel{h}).
Overall, it rejected four of eight candidates, including one overturned on visual inspection despite low random cross-validation error, keeping georeferencing only as a prior (\figref{fig:trace}\panel{a}).
On the unseen tie points, the submitted field achieves a median error of 14.7\px{} (\figref{fig:trace}\panel{i}; \secref{sec:calibration}).
The run took 114 tool calls, 61 minutes, and \$2.98; \secref{supp:morocco} traces a second run by \gpt{} on the 2023 Morocco earthquake.

\subsection{How the agents use the harness}
\label{sec:usage}

\paragraph{Notebooks and tool usage.}
Across all 30 runs of \gpt{} and \opus{}, every notebook logs scene facts, error-structure hypotheses, quantitative measurements, decisions with rationale, verification outcomes, and open risks, while 29 of 30 maintain a scored candidate ledger (\figref{fig:runs}\panel{a}).
Agents revise the notebook repeatedly as evidence evolves (medians of four versions for \gpt{} and three for \opus{}), yet never read it back once populated: it functions as a structured self-summary within the active conversation context rather than external retrieval.
Across all 60 runs, computation (shell and Python) accounts for most tool calls (65 to 76 per run on average), complemented by 7 to 12 \texttt{inspect} calls per run alongside \texttt{view\_image} checks (\figref{fig:runs}\panel{b}).

\paragraph{Pixel-scale visual judgments.}
Execution logs show agents making pixel-level perceptual judgments across modalities (\secref{supp:notebooks}).
On SpaceNet-9 02-2, \opus{} noted that a global candidate \emph{``looks OK at left/center''} but that \emph{``SAR features \textasciitilde{}+205 px x too far right (vertical road 9431 vs ref 9224, parking 8768 vs 8553)''}, directly reading coordinates of the same road and parking lot in both images.
On Jamaica-HC-2025-1, \gemini{} asked whether a bright coastal band was \emph{``a vertical misalignment of the coastline, or shallow water/reef''}, verified that the treeline above the sand aligned in both modalities, and checked roads and clearings at the headland base (\figref{fig:teaser}\panel{a}) before submitting.
On La~Palma-VE-2021, \gemini{} confirmed visually that local offsets were genuine and its global candidate was off by roughly 30\px{}; on Goma-VE-2021, \gpt{} rejected a candidate after spotting an \emph{``unsupported -70 to-85 y shift and artificial stretching''} along a hairpin road.
These visual checks directly govern which candidate is submitted.

\paragraph{Dense correspondences and self-coded descriptors.}
In the 30 runs of \gpt{} and \opus{}, a median of roughly 0.9 million automatic correspondences from four match sets enter each final field, compared with 28 to 308 manual tie points per scene, placing 99.5\% of scene area within 250\px{} (about 75~m) of a match in the median run.
MINIMA-RoMa contributes to all 30 fields, and 22 merge it with one to four additional matchers, most often MINIMA-LoFTR (12 fields) and RoMa (11).
Remaining coverage gaps correspond to open sea, optical clouds, fresh lava, and steep radar shadows where no reliable correspondence exists.
Notably, in six runs the agents went beyond the provided toolbox and implemented CFOG~\cite{ye2019fast} from scratch in Python as an additional cross-modal descriptor.

\begin{figure*}[tp]
\centering
\includegraphics[width=\textwidth]{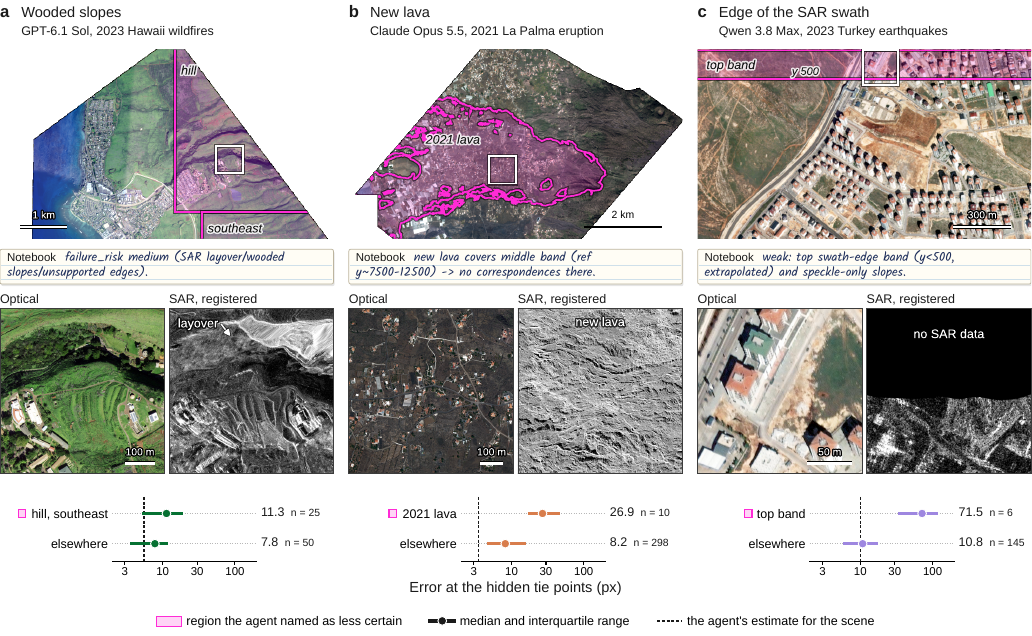}
\caption{\textbf{Where the agents say they are less certain, the errors are larger and exceed their estimates.}
\panel{a}--\panel{c},~One run each: the region the agent named itself (magenta; in \panel{b}, the 2021 lava it named, from the official outline), its notebook entry, a window in that region, and the errors at the hidden tie points inside and outside the region.}
\label{fig:selfcheck}
\end{figure*}

\subsection{How well the agents judge their own error}\label{sec:calibration}
Every submission reports an expected median error.
For \gpt{} and \opus{}, these self-estimates reliably rank scenes by difficulty (Spearman's $\rho=0.78$ and $0.80$ against measured tie-point medians, versus $0.16$ and $0.37$ for \gemini{} and \qwen{}), signaling where human review is warranted.
In absolute terms, however, all models are optimistic: measured median error exceeds the self-estimate in 54 of 60 runs, by a median factor of 1.23 for \gpt{}, 1.75 for \opus{}, 2.77 for \gemini{}, and 1.66 for \qwen{} (\figref{fig:runs}\panel{c}).
Moreover, every run set \texttt{accept=true}, including the run with the largest error (77.3\px{}, \qwen{} on SpaceNet-9 02-2): the numeric error estimate is informative, whereas the binary acceptance flag is not.

\paragraph{The agents also say where they are less certain.}
Beyond a single number, the agents often name the parts of a scene they trust least, at times with bounds in pixels.
For three runs that did, we scored the hidden tie points inside and outside those regions (\figref{fig:selfcheck}); the re-scored errors reproduce the released ones to within 0.01\px{}.
\gpt{} checked four regions of the 2023 Hawaii wildfire scene against matches it had not fitted and found the hill and the southeast least accurate (5.0 and 5.6\px{}, against 3.3\px{} in the town); at the tie points the errors there are larger than in the rest of the scene (median 11.3 against 7.8\px{}), and the southeast holds no tie point at all.
\opus{} noted that new lava covers the middle band of La~Palma (\emph{``ref y\textasciitilde{}7500-12500''}), leaving no correspondences there; the official outline of the 2021 flow field shows that this band holds its core but misses its northern and southern parts, and on the lava itself the ten tie points err by a median of 26.9\px{}, against 8.2\px{} elsewhere.
\qwen{} marked the top 500 rows of a SpaceNet-9 scene as extrapolated; the six tie points there err by a median of 71.5\px{}, against 10.8\px{} elsewhere.
In all three runs the errors inside the named region are larger (one-sided Mann--Whitney test, $p=0.03$, $0.0008$ and $0.001$), and most exceed the agent's estimate for the scene (72\%, 90\% and 83\% of the tie points there).
The agents thus point to the regions where they are weakest, but underestimate the error there.

%% file: sections/08_discussion.tex
\section{Discussion}
\label{sec:discussion}

\paragraph{Complementing matchers with judgment.}
Our results indicate that full-scene multimodal registration is bottlenecked less by the lack of strong matchers than by protocol selection and verification around them~\cite{corley2026are}.
The best fixed pipelines match the agents in median error (7.1 versus 6.8 to 8.8\px{}), proving that existing matchers already supply dense, accurate correspondences; what fails is locking tile extent, matcher selection, filtering, and acceptance rules before seeing the scene.
Rather than replacing learned or handcrafted matchers, the framework pairs specialist vision tools with generalist reasoning: for each scene, the agent decides which matchers to trust, at which scales to run them, how to fuse them, and even when to code a missing classical descriptor (\secref{sec:usage}).
Because new matchers join via a lightweight adapter and stronger LLMs swap in directly without retraining or pipeline retuning, advances in matching and in foundation models compound inside the same architecture.

\paragraph{Low-level perception through active inspection.}
Multimodal LLMs have a reputation for failing at visual correspondence and fine geometric reasoning~\cite{fu2024blink,tong2024eyes,rahmanzadehgervi2024vision}.
Here, models from four independent vendors locate the same road across optical and SAR imagery, quantify pixel-level offsets, and verify whether a candidate field removes distortion without any task-specific training, showing that this capability belongs to the current generation of frontier models rather than a single system.
Crucially, this performance is enabled by harness-mediated active perception~\cite{han2026vista}: instead of judging a downsampled whole scene in one forward pass, the agent actively zooms into full-resolution crops, switches visual encodings (checkerboards, color blends, despeckling), reads exact coordinates, and cross-checks visual hypotheses against quantitative diagnostics.
The sharp gap against our QGIS screenshot ablation (\secref{sec:ablations}) confirms that actionable low-level perception arises from pairing frontier models with structured visual and programmatic interfaces rather than from raw visual inputs alone.

\paragraph{Relative verification versus absolute calibration.}
Two empirical findings point to a shared boundary in agentic self-checking: adding a second reviewer agent with identical images and matchers yields no accuracy gain (\secref{sec:ablations}), and while leading agents rank scene difficulty reliably (Spearman's $\rho=0.78$ to $0.80$), they systematically underestimate absolute error and mark every submission as accepted (\secref{sec:calibration}).
Both reflect an asymmetry between relative and absolute verification.
Internal visual inspection and match cross-validation excel at comparing competing candidates on the same regions and identifying which scenes are harder, but they cannot guarantee absolute calibration without evidence independent of the matching loop, such as terrain consistency, physical sensor geometry, or explicit invertibility constraints.

\paragraph{Practicality and limitations.}
At US\$2--5 and 50--98 minutes per gigapixel scene, fully autonomous agentic registration is already economical and practical compared with manual expert registration of complex full-resolution imagery, which took four experts 1.4 to 7.6 hours per scene (\secref{sec:models}); for high-throughput archive workflows, fixed-pipeline cross-validation alerts can further scale throughput by routing only flagged scenes to an agent.
However, several limitations remain.
Our benchmark pairs post-event SAR with pre-event optical disaster scenes using one primary run per model and scene (two additional full runs of \gpt{} confirm tight run-to-run consistency at 11.7 and 11.3\px{} versus 10.6\px{}; \secref{supp:stats}), leaving other sensor pairs, wavelengths, and non-disaster terrains to future evaluation.
Manual tie points are also sparse on steep slopes, where true accuracy remains under-measured.
Finally, two agent weaknesses require targeted work: submitted fields can still fold locally, which explicit Jacobian checks in the field or submission tool can directly prevent, and optimistic self-estimates mean unattended deployment still requires calibrated uncertainty.

\section{Conclusion and outlook}
\label{sec:conclusion}
We have shown that multimodal remote sensing registration need not rely on rigid, hand-tuned pipelines.
By equipping general-purpose LLMs with interchangeable matchers, a dense displacement field tool, and full-resolution visual memory, our training-free framework, \ours{}, improves delivered georeferencing on every one of 15 full sub-meter optical--SAR scenes across four model vendors, reducing pooled mean error from 49.4 to 10.6--15.8 pixels at US\$2--5 and 50--98 minutes per scene, with the leading agents surpassing leave-one-out tie-point interpolation.
Rather than replacing existing matchers, the framework turns them into adaptive instruments that readily absorb future advances in both vision matching and foundation models.

Turing observed that discipline alone does not produce intelligence, and that what is required in addition is initiative~\cite{turing1948intelligent}.
In Earth observation, fixed pipelines supply the discipline; LLM agents that inspect full-resolution imagery and revise their own procedures begin to supply the initiative.
Because orthorectification, cloud masking, and cross-sensor fusion likewise hinge on scene-dependent choices that can be checked against the data, this visual-harness paradigm extends naturally beyond registration.
Advancing it from prototype to unattended operation will require calibrated spatial uncertainty, independent verifiers grounded in physical priors such as elevation or sensor geometry, and broader multi-sensor benchmarks.
As agents take over the execution of these workflows, the work of the remote sensing expert shifts from tuning pipelines to specifying what a product must satisfy and how it is to be checked.
Serving as the baseline for the 2027 IEEE GRSS Data Fusion Contest, \ours{} provides a concrete starting point for building and evaluating agentic Earth observation at real-scene scale.

\paragraph{Acknowledgements.}
This work was supported by JST NEXUS (Grant No. JPMJNX25CA), JST CRONOS (Grant No. JPMJCS25K5); the JSPS, KAKENHI under Grant Number 25K03145, 26K25581, and 26K21262.
Hongruixuan Chen was supported by the RIKEN Special Postdoctoral Researchers (SPDR) Program.
Pengyu Dai was supported by RIKEN Incentive Research Project 2026.

\paragraph{Data credits.}
The terrain in \figref{fig:harness}, \figref{fig:case} and \figref{fig:secondrun} is the Copernicus DEM GLO-30, produced using Copernicus WorldDEM-30 \copyright~DLR e.V. 2010--2014 and \copyright~Airbus Defence and Space GmbH 2014--2018, provided under COPERNICUS by the European Union and ESA; all rights reserved. The outline of the 2021 lava in \figref{fig:selfcheck}\panel{b} is from OpenStreetMap (\copyright~OpenStreetMap contributors, ODbL), drawn from the open data of the Cabildo de La~Palma.
Coastlines and land in the maps are from Natural Earth (public domain).